\documentclass[letterpaper,10pt,conference]{ieeeconf}
\IEEEoverridecommandlockouts
\usepackage[T1]{fontenc}
\usepackage{graphicx,booktabs,makecell,amsmath,amssymb}
\usepackage[nocompress]{cite}
\usepackage[table]{xcolor}
\definecolor{ourrow}{rgb}{0.85,0.85,1.0}
\definecolor{baserow}{rgb}{0.92,0.92,0.92}
\newsavebox{\tablemeasurebox}
\NewDocumentEnvironment{FittedTable}{m m +b}{%
  \begingroup
  \setlength{\tabcolsep}{0pt}%
  \sbox{\tablemeasurebox}{\begin{tabular}{#2}#3\end{tabular}}%
  \setlength{\tabcolsep}{\dimexpr(\linewidth-\wd\tablemeasurebox)/#1\relax}%
  \begin{tabular}{#2}#3\end{tabular}%
  \endgroup
}{}
\usepackage[hyphens]{url}
\usepackage{eso-pic}
\usepackage[hidelinks]{hyperref}
\hypersetup{
  pdftitle={RePairDrive: Contrastive Supervision from Generator Failures for Safer Trajectory Proposals in End-to-End Driving},
  pdfauthor={Mingyu Kim, Joonhee Lim, Dogun Kim, Junseong Kwak, Yongjae Lee, Seonmyeong Lee, Dongsuk Kum}}
\newcommand{\IEEESubmissionNotice}{\AddToShipoutPictureFG*{\AtPageLowerLeft{\raisebox{27pt}[0pt][0pt]{\makebox[\paperwidth]{%
  \parbox{\textwidth}{\centering\footnotesize This work has been submitted to the IEEE for possible publication.\\ Copyright may be transferred without notice, after which this version may no longer be accessible.}}}}}}
\title{\vspace{-12pt}\LARGE\bfseries RePairDrive: Contrastive Supervision from Generator Failures\\ for Safer Trajectory Proposals in End-to-End Driving}
\author{\raisebox{13pt}[\height][0pt]{\begin{tabular}[t]{@{}c@{}}
\normalsize Mingyu Kim, Joonhee Lim, Dogun Kim, Junseong Kwak, Yongjae Lee, Seonmyeong Lee, and Dongsuk Kum$^{*}$\\
\normalsize Korea Advanced Institute of Science and Technology (KAIST)\\
\normalsize \{mingyu\_kim, kingear3, dogun.kim, junseong.kwak, yongjae.lee, seonmyeong.lee, dskum\}@kaist.ac.kr
\end{tabular}}\thanks{$^{*}$Corresponding author.}}
\begin{document}
\IEEESubmissionNotice
\maketitle
\thispagestyle{empty}\pagestyle{empty}
\begin{abstract}
\looseness=-1 Selection-based planners have become a leading paradigm in end-to-end driving: a Generator produces multiple trajectory proposals, and a Scorer evaluates them to select one for execution. However, as long as unsafe proposals remain in the proposal set, a scoring error can lead the planner to choose an unsafe one. To address this problem, we propose RePairDrive, a contrastive post-training framework that reduces safety violations across the proposal set by training the Generator with corrective supervision tailored to individual unsafe proposals in the set. For a given unsafe proposal, we adjust its speed or path to construct a corrective positive target that resolves the violation. We then construct a hard negative target that retains the violation but lies near the safety bound\-ary. The positive target offers a safe alternative, and its contrast with the hard negative provides explicit supervision for that boundary. During post-training, a contrastive correction loss pulls each Generator prediction that produced an unsafe pro\-posal toward its positive target and away from its hard negative. Applied to DrivoR, RePairDrive reduces unsafe proposals by 41.4\% on NAVSIM-v2 navtest and achieves state-of-the-art per\-formance (91.6 EPDMS). In zero-shot closed-loop evaluation, it also sets the state of the art on HUGSIM (39.9 HD-Score) and improves the AlpaSim scene score by 5.1 points over DrivoR.

\end{abstract}
\section{Introduction}
End-to-end (E2E) planning has become a prominent approach to autonomous driving, predicting trajectories directly from sensor observations and ego state. Earlier E2E planners often used imitation learning to predict a single trajectory~\cite{uniad,vad}. Recent selection-based planners consider multiple ways to navigate the same scene and have shown strong planning performance~\cite{hydramdp,drivor,drivesuprim,diffusiondrive}. These planners typically consist of two modules: a Generator that produces multiple trajectory proposals and a Scorer that evaluates their safety and driving quality to select one for execution.

However, the Generator can produce unsafe proposals that cause collisions, leave the drivable area, or violate driving-direction constraints. Such proposals can differ only subtly from safe ones: a slight difference in braking timing can separate a safe stop from a rear-end collision. Because such differences are difficult for the Scorer to distinguish~\cite{drivesuprim}, a scoring error can lead the planner to choose an unsafe proposal even when a safe alternative exists. This risk persists as long as unsafe proposals remain in the proposal set, making it essential to reduce safety violations across the set.

Some methods address such violations by contrasting hu\-man demonstrations with hard negatives (unsafe trajectories close to them)~\cite{beyonddrive,reworld}. This contrast helps planners learn safety boundaries by showing which small changes can make a safe trajectory unsafe. However, these methods still use one demonstration per scene as the only positive target. In a selection-based planner, where the Generator produces many proposals, a single demonstration cannot guide them toward multiple safe alternatives in each scene. Other methods offer such alternatives by training the Generator on additional safe trajectories in the same scene~\cite{clover,drivejepa}. However, without unsafe counterparts to contrast against, they give the Gener\-ator no explicit supervision for safety boundaries. In short, neither line of work gives the Generator both multiple safe alternatives and explicit supervision for safety boundaries.

\begin{figure*}[t]
\centering
\includegraphics[width=\textwidth]{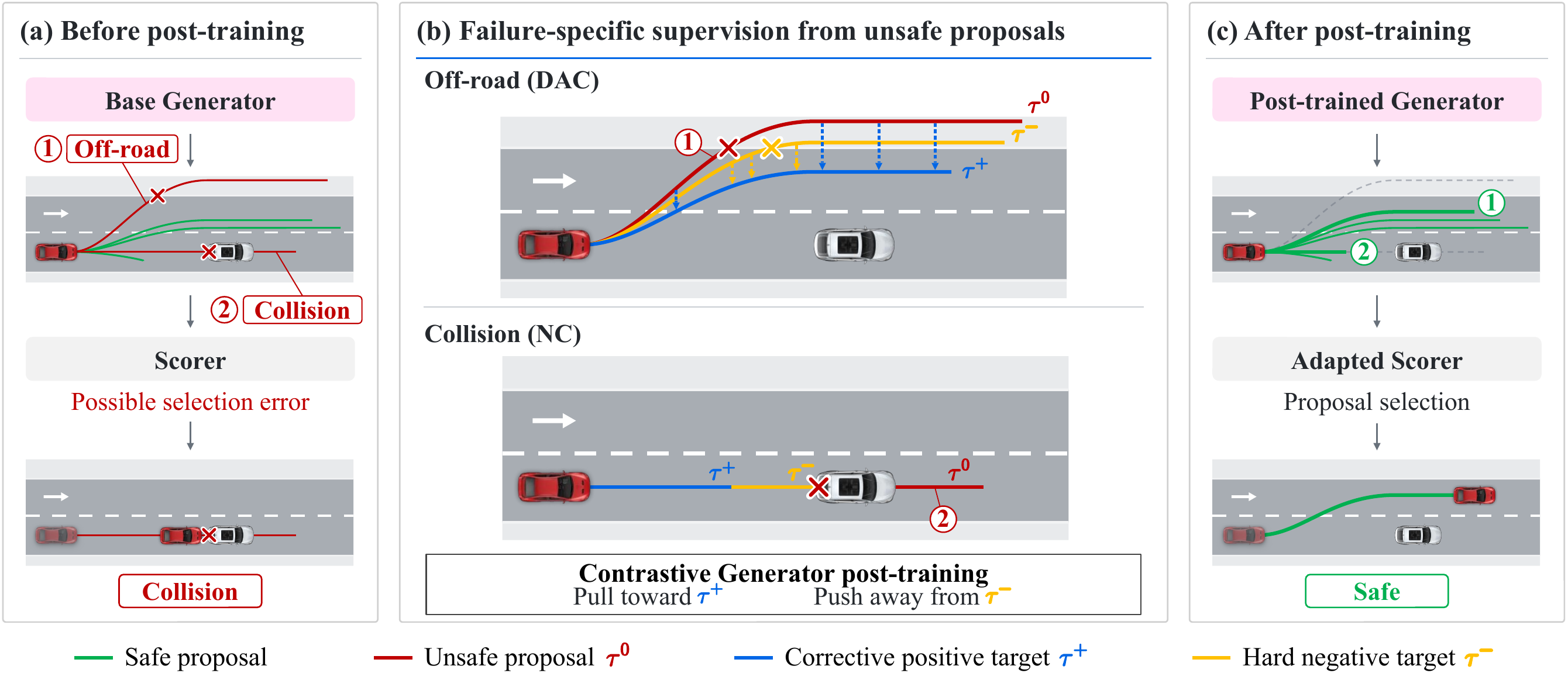}
\caption{\textbf{RePairDrive overview.} (a) The base Generator may produce unsafe proposals that the Scorer can mistakenly select. (b) From an unsafe proposal $\tau^{0}$, we construct a failure-specific target pair. The corrective positive target $\tau^{+}$ resolves the violation and provides a safe alternative. The hard negative target $\tau^{-}$ retains the violation but lies near the safety boundary, so the contrast between $\tau^{+}$ and $\tau^{-}$ supervises that boundary. The contrastive correction loss pulls the Generator prediction that produced $\tau^{0}$ toward $\tau^{+}$ and pushes it away from $\tau^{-}$. (c) After post-training, the adapted Scorer selects from a proposal set with fewer unsafe proposals. Crosses mark failure points. Training also covers driving-direction compliance (DDC) failures (not shown).}\label{fig:corrective-supervision}
\end{figure*}

\looseness=-1 To provide both, we propose RePairDrive, a contrastive post-training framework for selection-based planners. It trains the base Generator with corrective supervision tailored to individual unsafe proposals in the proposal set, reducing safety violations across the set (Fig.~\ref{fig:corrective-supervision}). To construct supervi\-sion targets for an unsafe proposal, we first generate correc\-tion candidates by adjusting its speed or path. The violated constraint determines the adjustment, such as slowing down before a collision or steering back into the drivable area. The failure point (the first simulated pose at which the violation is detected) guides where and when to correct. We then select a corrective positive target that resolves the violation and construct a hard negative target that retains the violation but lies near the safety boundary. The positive targets thus offer multiple safe alternatives in the same scene, and the contrast within each target pair provides explicit, constraint-specific supervision for that boundary. With these pairs, we post-train the Generator using our contrastive correction loss, which pulls each prediction that produced an unsafe proposal toward its positive target and away from its hard negative. The Scorer is then adapted to the new proposal distribution. To complement the base planner's scene representation, we also provide both modules with learned auxiliary scene tokens.

With DrivoR~\cite{drivor} as the base planner, RePairDrive reduces unsafe proposals by 41.4\% on NAVSIM-v2 navtest~\cite{navsimv2}, nearly halving the share of scenes with unsafe proposals (67.1\% to 35.9\%). It achieves state-of-the-art results of 91.6 EPDMS on this benchmark and 39.9 HD-Score on zero-shot HUGSIM~\cite{hugsim}, improving over DrivoR by 0.9 and 4.2 points. It also raises the AlpaSim~\cite{alpasim} scene score by 5.1 points.

Our contributions are as follows:
\begin{enumerate}
\item RePairDrive is a contrastive post-training framework for selection-based planners that trains the Generator with corrective supervision tailored to its own failures.
\item The contrastive correction loss jointly provides a safe alternative and explicit safety-boundary supervision, using a failure-specific target pair per unsafe proposal.
\item RePairDrive reduces safety violations across the pro\-posal set, achieves state-of-the-art results on NAVSIM-v2 and HUGSIM, and improves driving in AlpaSim.
\end{enumerate}

\section{Related Work}
\subsection{End-to-End Autonomous Driving}
Early E2E planners typically regressed a single trajectory to imitate human demonstrations. Among them, UniAD~\cite{uniad} connects perception, prediction, and planning through unified queries, while VAD~\cite{vad} plans with vectorized representations of maps and agent motion. To capture diverse driving behaviors, recent selection-based planners score multiple trajectory proposals to select the final trajectory~\cite{hydramdp,diffusiondrive,sparsedrivev2,drivesuprim,drivor}. Hydra-MDP~\cite{hydramdp} scores trajectories from a fixed vocabulary by combining human imitation with simulator-derived metric distillation. DiffusionDrive~\cite{diffusiondrive} generates multimodal proposals from trajectory anchors through truncated diffusion. DrivoR~\cite{drivor} pairs a learned Generator and Scorer with compact scene representations based on camera-register tokens. We apply RePairDrive to DrivoR, given its strong planning performance and trainable Generator.

\subsection{Learning Safety for End-to-End Planning}
Safety is essential for autonomous driving, and methods that improve it during planner training generally fall into two groups, policy optimization and trajectory supervision beyond human demonstrations. DiffusionDriveV2~\cite{diffusiondrivev2} and RAF-VLA~\cite{rafvla} use GRPO-based reinforcement learning with PDMS rewards, the former with an added collision penalty. DriveDPO~\cite{drivedpo} uses DPO-based policy refinement with safety scores. Such feedback indicates which sampled trajectories to favor or avoid, leaving open where the safety boundary of a particular violation lies and how to construct a safe alternative that resolves it.

For trajectory supervision, hard negatives close to human demonstrations help planners learn safety boundaries. BeyondDrive~\cite{beyonddrive} generates such negatives with flow matching and repels predictions from them, and ReWorld~\cite{reworld} uses geometrically close but low-scoring trajectories as negatives in a world action model. Yet the demonstration remains their only positive target. Additional imitation targets, such as evaluator-filtered pseudo-expert trajectories in CLOVER~\cite{clover} and simulator-generated trajectories in Drive-JEPA~\cite{drivejepa}, provide safe alternatives in the same scene but give the Generator no unsafe counterparts that mark safety boundaries. AlignDrive~\cite{aligndrive} constructs safe alternatives that resolve collisions with inserted virtual agents, but draws them from the demonstration rather than from failures the planner produces. 
RePairDrive instead post-trains the Generator on target pairs constructed from its own unsafe proposals, providing both safe alternatives and explicit, constraint-specific supervision for safety boundaries.

\section{Method}
\subsection{Overview}
\begin{figure*}[t]
\centering
\includegraphics[width=\textwidth]{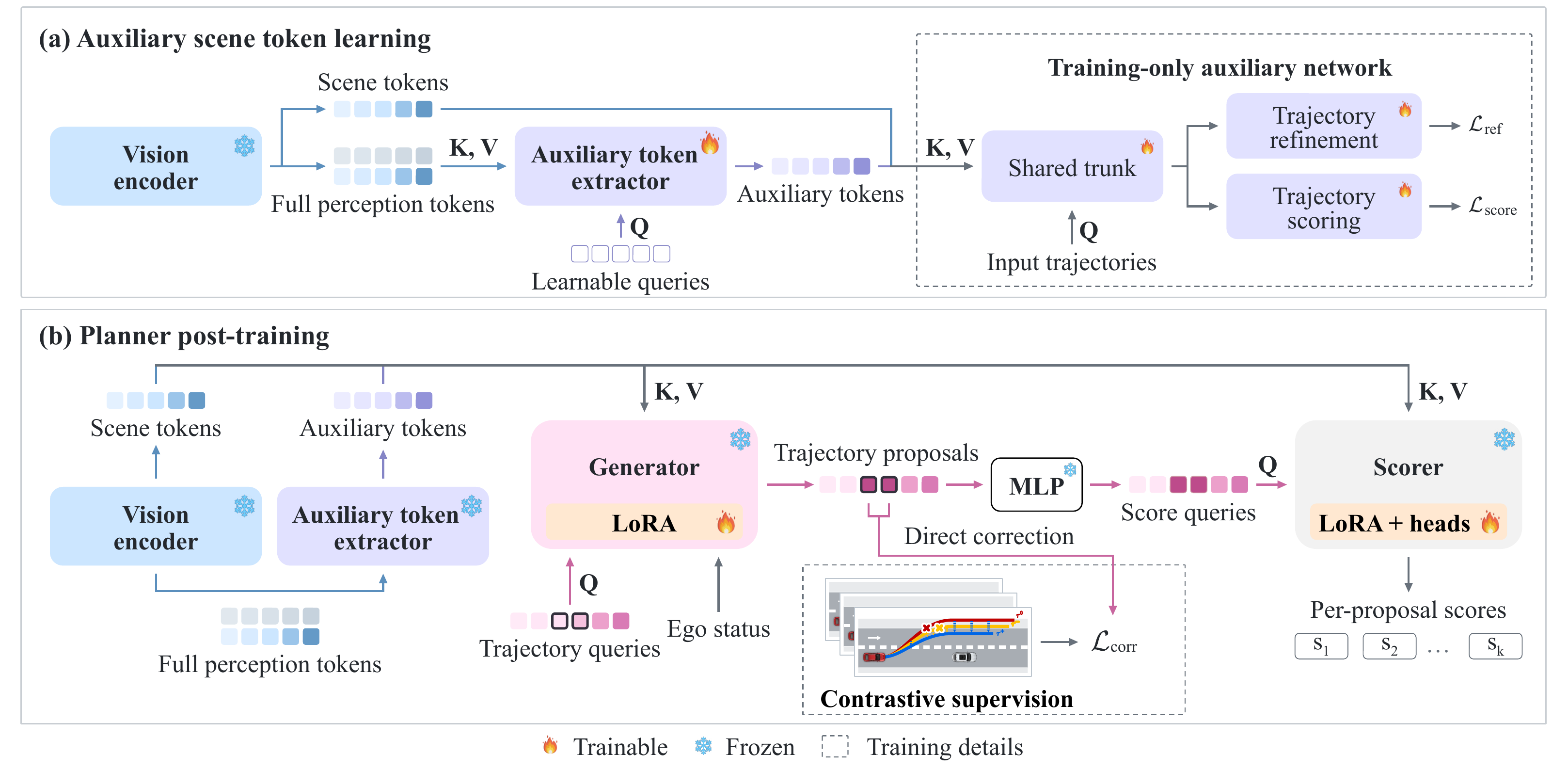}
\caption{\textbf{RePairDrive training pipeline.} (a) Auxiliary scene tokens are learned from full perception tokens through trajectory refinement and scoring to complement the compact scene tokens. (b) With the auxiliary token extractor frozen, the Generator is post-trained with LoRA using these tokens and compact scene tokens. The original imitation loss is retained, and only the trajectory queries with corrective positive targets (outlined) receive direct correction through the contrastive correction loss. The Scorer is then adapted to the new proposal distribution.}\label{fig:post-training-pipeline}
\end{figure*}
RePairDrive post-trains a selection-based planner with contrastive supervision from the base Generator's own unsafe proposals. We use DrivoR~\cite{drivor} as the base planner. In DrivoR, the Generator and Scorer attend only to compact scene tokens, a small subset of the vision encoder's full perception tokens. The Generator decodes each of $K=64$ trajectory queries into a four-second proposal of $T=8$ poses (position and heading), and the Scorer selects the highest-scoring one. After constructing target pairs offline, we post-train the Generator and then adapt the Scorer, both with auxiliary scene tokens learned in advance (Fig.~\ref{fig:post-training-pipeline}).

NAVSIM-v2~\cite{navsimv2} simulates each proposal at 10\,Hz by tracking it with an LQR controller on a kinematic bicycle model and scores the simulated motion. We use these scores without human-reference filtering, so violations count even if the human demonstration incurs the same penalty. We call a proposal unsafe if its score for no at-fault collisions (NC), drivable-area compliance (DAC), or driving-direction compliance (DDC) is below~1. We also use traffic-light compliance (TLC) and time-to-collision compliance (TTC) as additional criteria for target construction.

\subsection{Target Pair Construction}\label{sec:target-construction}
To supervise both the correction of each failure and the safety boundary, we seek a positive target $\tau^+$ and a hard negative $\tau^-$ for each unsafe proposal $\tau^0$.

\looseness=-1\relax \textbf{Unsafe proposal mining.} In each training scene, we evaluate all $K$ proposals of the base Generator and mine those that violate exactly one of NC, DAC, or DDC while passing the other two and TLC. We focus on single violations so that each target pair explicitly supervises both the correction and the safety boundary for one specific constraint. With multiple violations, a hard negative that retains all of them would need to lie just across several safety boundaries at once, making constraint-specific supervision difficult. To limit redundancy, we keep up to eight representative unsafe proposals per scene by running k-medoids~\cite{kmedoids} within each constraint group, using the Euclidean distance over failure timing, path length, final lateral offset, and heading change. When a scene has more than eight, the eight slots are allocated across groups as evenly as possible, with at least one per group.

\looseness=-1\relax \textbf{Constraint-specific correction sampling.} For each $\tau^0$, we locate its failure point, the first simulated pose where the violation is detected. The failure point guides where and when to correct, and the violated constraint determines the adjustment. For NC, the main adjustments slow $\tau^0$ by about 10\% to 50\% along its original path before the predicted collision, steer it around the obstacle, or both. For DAC, they shift $\tau^0$ sideways to reach $0.30$ to $1.20$\,m of clearance from the drivable-area edge or steer it back into the area. For DDC, they use similar shifts or align $\tau^0$ with the route's driving direction, sometimes with mild slowing. We vary the strength and start time of these and other adjustments, most of which begin before the failure point. This yields about 50 rule-based correction candidates per $\tau^0$ on average. We then evaluate each candidate with the same NAVSIM-v2 simulation.

\looseness=-1\relax \textbf{Positive selection.} To provide a safe correction, $\tau^+$ must pass NC, DAC, DDC, and TLC, as well as geometric checks on route consistency and trajectory shape. We group passing candidates into bins based on their NAVSIM-v2 scores and prioritize higher-scoring bins. We measure DAC and DDC clearance as the minimum signed distance to the drivable-area and route-lane boundaries, respectively, over applicable simulated poses including the initial state. Within each bin, we first prefer candidates with at least $0.50$\,m of clearance from the relevant boundary for DAC and DDC corrections, and those that pass TTC for NC corrections, to keep $\tau^+$ safe under small deviations. Remaining ties are broken by motion-limit compliance, smoothness, and finally proximity to $\tau^0$, so that $\tau^+$ corrects $\tau^0$ rather than replacing it.

Positive-target criteria differ by training stage. Generator supervision directly shapes the proposals, so we use a stricter criterion to keep high-quality corrections, requiring the target to match or exceed the human demonstration's score, pass TTC, and have at least $0.30$\,m of clearance for each applicable boundary. Auxiliary learning (Sec.~\ref{sec:aux-learning}) shapes only the auxiliary scene tokens, so we use a looser criterion to cover more scenes, accepting targets whose score is at most $0.20$ below the human demonstration's score.

\textbf{Hard negative construction.} To contrast with $\tau^+$ across the safety boundary, we seek a hard negative that retains the original violation and passes the other two constraints, TLC, and the same geometric checks. We first weaken the adjustment that produced $\tau^+$, applying it at fractions $\{0.1,0.2,0.3,0.4,0.6,0.8\}$ of its strength with the same start time, and select the valid candidate closest to $\tau^+$ by mean L2 distance. If none qualifies, we interpolate trajectory poses between $\tau^0$ and $\tau^+$ at the same fractions and apply the same selection rule. If neither step yields a valid hard negative, we check the sampled correction candidates and then $\tau^0$, and use only the positive target if none qualifies.

\begin{table*}[t]\centering\footnotesize
\caption{Performance on NAVSIM-v2 navtest}\label{tab:navsim}
\begin{FittedTable}{24}{l|ccccccccc|cc}\toprule
Method & NC \ensuremath{\uparrow} & DAC \ensuremath{\uparrow} & DDC \ensuremath{\uparrow} & TLC \ensuremath{\uparrow} & EP \ensuremath{\uparrow} & TTC \ensuremath{\uparrow} & LK \ensuremath{\uparrow} & HC \ensuremath{\uparrow} & EC \ensuremath{\uparrow} & \textbf{EPDMS}$^{*}$ \ensuremath{\uparrow} & \textbf{EPDMS} \ensuremath{\uparrow} \\ \midrule
DiffusionDriveV2~\cite{diffusiondrivev2}\textsuperscript{\ensuremath{\dagger}} & 97.7 & 96.6 & 99.2 & 99.8 & 88.9 & 97.2 & 96.0 & 97.8 & 91.0 & 85.5 & 87.5 \\
DiffusionDrive~\cite{diffusiondrive}\textsuperscript{\ensuremath{\ddagger}} & 98.2 & 96.2 & 99.5 & 99.8 & 87.4 & 97.3 & 96.9 & 98.4 & 87.7 & 84.7 & 88.2 \\
SparseDriveV2~\cite{sparsedrivev2} & 98.1 & 98.1 & 99.6 & 99.8 & 91.1 & 97.3 & 96.9 & 98.2 & 78.4 & 86.7 & 90.1 \\
CLOVER~\cite{clover} & 99.4 & 99.3 & 99.5 & 99.8 & 86.9 & 98.9 & 95.2 & 98.2 & 75.5 & 87.2 & 90.4 \\
MeanFuser + BeyondDrive~\cite{meanfuser,beyonddrive}\textsuperscript{\ensuremath{\S}} & 98.5 & 98.5 & 99.5 & 99.8 & 87.4 & 97.8 & 97.3 & 98.3 & 87.7 & 87.0 & 90.6 \\
DriveStack-VLA~\cite{drivestackvla} & 99.4 & 98.4 & 99.7 & 99.9 & 87.4 & 99.0 & 98.0 & 97.3 & 82.5 & 87.3 & 91.0 \\
\rowcolor{baserow}DrivoR~\cite{drivor}\textsuperscript{\ensuremath{\S}} & 99.3 & 99.2 & 99.7 & 99.8 & 87.4 & 98.8 & 95.8 & 98.0 & 75.5 & 87.1 & 90.7 \\
\rowcolor{ourrow}\textbf{RePairDrive} & 99.3 & 99.1 & 99.7 & 99.7 & 88.7 & 98.9 & 95.7 & 98.3 & 81.8 & \textbf{87.9} & \textbf{91.6} \\
\bottomrule
\end{FittedTable}

\par\smallskip
\begin{minipage}{\linewidth}\footnotesize\rmfamily
$^{*}$EPDMS before the human-reference filtering fix~\cite{navsimfix}. $^{\dagger}$Reported in~\cite{sparsedrivev2}. $^{\ddagger}$Reported in~\cite{drivestackvla}. $^{\S}$Our evaluation.
\end{minipage}
\vspace{-6mm}
\end{table*}
\subsection{Planner Post-Training}\label{sec:planner-posttraining}
To preserve the base planner's overall driving performance, we freeze the pretrained weights except the Scorer's score heads. We instead train low-rank adaptation (LoRA) modules in the Generator's trajectory head and the last two of its four decoder blocks, and in all four Scorer decoder blocks. The adapted decoder blocks attend to compact and auxiliary scene tokens (Sec.~\ref{sec:aux-learning}).

\textbf{Generator supervision.} At each update, the original winner-takes-all imitation loss $\mathcal L_{\rm imit}$~\cite{drivor} supervises the current proposal closest to the human demonstration in each scene by mean pose L1 distance. For contrastive supervision, the mined unsafe proposal $\tau^0$, the positive target $\tau^+$, and the optional hard negative $\tau^-$ remain assigned to the query that produced $\tau^0$ and supervise its current prediction $\hat{\tau}$, so that the query learns to correct its own failure. The positive regression loss $\mathcal L_{\rm pos}=D_1(\hat{\tau},\tau^{+})$ pulls $\hat{\tau}$ toward $\tau^{+}$, where $D_1$ is the mean L1 distance between corresponding poses.

\textbf{Negative ranking and unsafe proposal repulsion.} Both terms guide $\hat{\tau}$ away from $\tau^{0}$, using $\tau^{-}$ as a reference near the safety boundary of the violated constraint. Negative ranking acts near the violation, pushing $\hat{\tau}$ away from $\tau^{-}$ toward $\tau^{+}$ with a margin proportional to the distance between them.
\begin{align}
 \mathcal L_{\rm neg}&=\max\bigl\{0,\,D_{2,\mathcal W}(\hat{\tau},\tau^{+})-D_{2,\mathcal W}(\hat{\tau},\tau^{-})\nonumber\\
 &\qquad\quad +(2\rho-1)D_{2,\mathcal W}(\tau^{-},\tau^{+})\bigr\}.\label{eq:negative-ranking}
\end{align}
Here $D_{2,\mathcal W}$ averages pose L2 distances over a window $\mathcal W$, which includes the trajectory pose at or immediately after the first simulated violation by $\tau^{-}$ and up to three preceding poses for NC or two for DAC and DDC. Along the line segment from $\tau^{-}$ to $\tau^{+}$, negative ranking reaches zero at fraction $\rho$. Beyond this point, positive regression still applies.

Unsafe proposal repulsion acts over the full trajectory, pushing $\hat{\tau}$ away from $\tau^{0}$ in the direction of $\tau^{-}$.
\begin{equation}\label{eq:unsafe-repulsion}
 \mathcal L_{\rm rep}=D_2(\hat{\tau},\tau^{-})-D_2(\hat{\tau},\tau^{0})+D_2(\tau^{0},\tau^{-}),
\end{equation}
where $D_2$ averages L2 distances over all poses. We omit this term if $\tau^{-}=\tau^{0}$ or $\tau^{-}$ is absent. Along the ray from $\tau^{0}$ through $\tau^{-}$, unsafe proposal repulsion reaches zero at $\tau^{-}$.

\textbf{Query losses.} For query $j$ in scene $s$, the correction loss $\mathcal L_{\rm corr}^{s,j}$ combines the terms, with unavailable terms set to zero.
\begin{equation}
 \mathcal L_{\rm corr}^{s,j}=\mathcal L_{\rm pos}+\lambda_{\rm neg}\mathcal L_{\rm neg}
                      +\lambda_{\rm rep}\mathcal L_{\rm rep}.\label{eq:failure-loss}
\end{equation}

\looseness=-1\relax \textbf{Scene-weighted optimization.} For each scene $s$ in a batch, $m_s$ counts the queries selected for correction, and we average their losses. We treat $m_s$ as a proxy for scene difficulty and weight each scene by $m_s^\beta$, where $\beta$ controls how strongly difficult scenes are emphasized.
\begin{equation}\label{eq:scene-correction}
 \mathcal L_{\rm corr}=
 \frac{\sum_{s:m_s>0} m_s^\beta\bigl( (1/m_s)\sum_{j=1}^{m_s}a_{s,j}\mathcal L_{\rm corr}^{s,j}\bigr)}
      {\sum_{s:m_s>0}m_s^\beta}.
\end{equation}
The mask $a_{s,j}$ is zero if query $j$ is the current imitation winner, so the two losses do not pull one query toward different targets. The total Generator post-training loss $\mathcal L_{\rm gen}$ combines the imitation loss with the contrastive correction loss weighted by $\lambda_{\rm corr}$.
\begin{equation}
 \mathcal L_{\rm gen}=\mathcal L_{\rm imit}+\lambda_{\rm corr}\mathcal L_{\rm corr}.
\end{equation}

\textbf{Scorer adaptation.} To adapt the Scorer to the new proposal distribution, we regenerate all $K$ proposals of each training scene with the frozen post-trained Generator. An MLP embeds each proposal as a score query, as in the base Scorer~\cite{drivor}, and the query attends to compact and auxiliary scene tokens. We initialize from the base Scorer and fine-tune its trainable parameters on the regenerated proposals, using binary cross-entropy with their NAVSIM-v2 labels.

\subsection{Auxiliary Scene Token Learning}\label{sec:aux-learning}
Compact scene tokens may miss scene details needed to learn corrections and safety boundaries. An auxiliary token extractor therefore uses ten learnable queries to attend to the frozen vision encoder's full perception tokens and produce 256-dimensional auxiliary scene tokens. We train it with a training-only auxiliary network, which encodes an input trajectory in a shared trunk that attends to the compact and auxiliary scene tokens. A refinement head on the trunk mirrors the Generator's correction task, and a scoring head mirrors the Scorer's safety assessment. Both tasks update the trunk and extractor while the Generator and Scorer stay frozen. We then freeze the extractor for planner post-training.

\textbf{Trajectory refinement.} The refinement head takes $\tau^0$ or a distinct $\tau^-$ as input and predicts a per-pose correction that is added to it, moving the trajectory toward $\tau^+$. The refinement objective $\mathcal L_{\rm ref}$ is the scene-weighted correction loss in \eqref{eq:failure-loss} and \eqref{eq:scene-correction}, with $a_{s,j}=1$ and each refined trajectory in place of $\hat{\tau}$. Unsafe proposal repulsion applies only when the input is $\tau^0$.

\looseness=-1\relax \textbf{Trajectory scoring.} We train on evaluated trajectories, including the base Generator's proposals and constructed targets, to cover both sides of the safety boundary. The head predicts NC and TTC compliance for the whole trajectory using binary cross-entropy. For DAC and DDC, which depend on distances to boundaries, it predicts the minimum clearances in each of the eight future intervals. A smooth L1 loss weighted toward zero clearance emphasizes the safety boundary. The four metric losses sum to $\mathcal L_{\rm score}$. With scoring weight $\lambda_{\rm score}$, the auxiliary objective is $\mathcal L_{\rm aux}=\mathcal L_{\rm ref}+\lambda_{\rm score}\mathcal L_{\rm score}$.

\section{Experiments}\label{sec:experiments}
\subsection{Benchmarks and Metrics}

\textbf{NAVSIM-v2 (Table~\ref{tab:navsim}).} We evaluate four-second plans in a single stage on navtest~\cite{navsimv2,navsim}. The extended PDM score (EPDMS) multiplies the NC, DAC, DDC, and TLC scores by a weighted average of ego progress (EP), time-to-collision compliance (TTC), lane keeping (LK), history comfort (HC), and extended comfort (EC).

\textbf{HUGSIM (Table~\ref{tab:hugsim}).} We follow DrivoR's zero-shot closed-loop protocol on the 345 HUGSIM scenarios across four difficulty levels~\cite{hugsim,drivor}. Route completion (RC) measures the fraction of the assigned route the ego vehicle completes. HD-Score multiplies RC by the average quality score over the rollout to account for safety and comfort.

\textbf{AlpaSim (Table~\ref{tab:alpasim}).} We use AlpaSim~\cite{alpasim} for zero-shot closed-loop evaluation on 441 validation scenes~\cite{alpasimchallenge} of the NVIDIA Physical AI AV NuRec dataset~\cite{physicalai}, reconstructed with NuRec~\cite{3dgut}. We evaluate all methods under the protocol of~\cite{alpasimgarage} without the rendered ego-vehicle hood. Scene score rewards route progress but is zero for rollouts with an at-fault collision, off-road driving, or corridor exit (a lateral deviation of 4~m or more from the recorded ego trajectory). We also report meters per incident, the total distance driven divided by the number of at-fault collisions and off-road events.

\subsection{Implementation Details}
We initialize from the released DrivoR checkpoint trained on NAVSIM-v1 trainval (navtrain and navval)~\cite{drivor}, retaining its four-camera DINOv2 ViT-S/14 backbone. We train on navtrain and tune on navval, then rerun the full pipeline (Fig.~\ref{fig:post-training-pipeline}) on trainval for the final model without extra planner training data. For Generator supervision, 151,319 of the 300,654 mined unsafe proposals (50.3\%) yielded an eligible positive target. Among these, 92.3\% were paired with a hard negative distinct from $\tau^0$, 4.9\% with $\tau^0$ itself, and 2.8\% with no hard negative. We use LoRA rank 4, $\lambda_{\rm score}=0.05$, $\beta=0.30$, $\rho=0.30$, and $(\lambda_{\rm corr},\lambda_{\rm neg},\lambda_{\rm rep})=(0.32,0.32,0.20)$. We train the auxiliary network, Generator, and Scorer for 8, 12, and 10 epochs, respectively, using AdamW with batch size 64 and a learning rate of $1\times10^{-4}$ ($5\times10^{-5}$ for the Generator). The full pipeline, including offline data preparation, takes about 31 hours (8 hours for optimization) on up to 4 RTX 3090 GPUs. At inference, the latency overhead over DrivoR is 4.2\%.

\begin{table}[t]\centering\footnotesize
\caption{Zero-shot closed-loop performance on HUGSIM}\label{tab:hugsim}
\begin{FittedTable}{22}{l|ccccc|ccccc}\toprule
 & \multicolumn{5}{c|}{RC $\uparrow$} & \multicolumn{5}{c}{HD-Score $\uparrow$} \\\cmidrule(lr){2-6}\cmidrule(l){7-11}
Method & E & M & H & X & \textbf{Avg.} & E & M & H & X & \textbf{Avg.} \\ \midrule
LTF~\cite{transfuser}\textsuperscript{\ensuremath{\dagger}} & 67.8 & 35.1 & 26.2 & 40.5 & 38.9 & 58.9 & 18.0 & 9.8 & 25.9 & 23.7 \\
UniAD~\cite{uniad}\textsuperscript{\ensuremath{\dagger}} & 78.4 & 60.5 & 33.6 & 17.8 & 45.9 & 64.9 & 45.8 & 20.6 & 6.6 & 32.7 \\
LDiP~\cite{ldip}\textsuperscript{\ensuremath{\ddagger}} & 85.5 & 50.3 & 29.0 & 19.4 & 44.7 & 82.0 & 40.7 & 20.6 & 10.6 & 36.7 \\
DrivoR + SimScale\textsuperscript{\ensuremath{\S}} & 70.4 & 54.4 & 28.2 & 39.2 & 46.4 & 64.8 & 50.3 & 16.8 & 25.8 & 38.1 \\
Gigapixel-DrivoR~\cite{gigapixel} & 78.6 & 60.7 & 32.7 & 35.4 & 50.1 & 67.4 & 51.9 & 19.1 & 21.6 & 38.5 \\
\rowcolor{baserow}DrivoR~\cite{drivor} & 80.9 & 50.5 & 33.8 & 47.1 & 49.8 & 73.3 & 34.6 & 18.8 & 32.5 & 35.7 \\
\rowcolor{ourrow}\textbf{RePairDrive} & 79.6 & 61.5 & 31.3 & 37.9 & \textbf{50.7} & 73.6 & 50.5 & 19.3 & 25.7 & \textbf{39.9} \\
\bottomrule
\end{FittedTable}

\par\smallskip
\begin{minipage}{\linewidth}\footnotesize\rmfamily
E: Easy, M: Medium, H: Hard, X: Extreme. Avg. is the average of the four levels weighted by their scenario counts (345 in total).\par
$^{\dagger}$Reported in~\cite{drivor}. $^{\ddagger}$Controller tuned for closed-loop driving, with averages as reported in~\cite{ldip}. $^{\S}$DrivoR~\cite{drivor} with SimScale~\cite{simscale} data, reported in~\cite{gigapixel}.
\end{minipage}
\vspace{-4mm}
\end{table}
\subsection{Main Results}
\begin{table*}[t]\centering\footnotesize
\caption{Zero-shot closed-loop performance on AlpaSim}\label{tab:alpasim}
\begin{FittedTable}{14}{l|ccccc|c}\toprule
Method & \makecell{Route prog.\ (\%)\,$\uparrow$} & \makecell{m/incident\,$\uparrow$} & \makecell{Corridor exit (\%)\,$\downarrow$} & \makecell{Off-road (\%)\,$\downarrow$} & \makecell{At-fault coll.\ (\%)\,$\downarrow$} & \textbf{Scene score}\,$\uparrow$ \\ \midrule
DiffusionDrive + SimScale~\cite{diffusiondrive,simscale} & 41.7 & 179 & 20.4 & 23.6 & 10.7 & 30.1 \\
LTF + SimScale~\cite{transfuser,simscale} & 47.4 & 227 & 27.0 & 21.1 & 10.4 & 32.5 \\
\rowcolor{baserow}DrivoR~\cite{drivor} & 46.2 & 196 & 23.1 & 19.7 & 15.4 & 34.1 \\
\rowcolor{ourrow}\textbf{RePairDrive} & 47.1 & 242 & 20.4 & 17.2 & 12.0 & \textbf{39.2} \\
\bottomrule
\end{FittedTable}

\par\smallskip
\begin{minipage}{\linewidth}\footnotesize\rmfamily
All results are from our evaluation.
\end{minipage}
\vspace{-6mm}
\end{table*}
\begin{table}[t]\centering\footnotesize
\caption{Trajectory proposal safety on NAVSIM-v2 navtest}\label{tab:proposals}
\setlength{\tabcolsep}{1pt}
\textbf{(a) Proposal-level safety}\par\smallskip
\begin{FittedTable}{14}{ll|ccccc}\toprule
Subset & Model & NC \ensuremath{\uparrow} & DAC \ensuremath{\uparrow} & DDC \ensuremath{\uparrow} & Unsafe $\downarrow$ & Red. (\%) $\uparrow$ \\ \midrule
All 64 & DrivoR & 94.0 & 91.9 & 98.1 & 117,191 & --- \\
\rowcolor{ourrow}All 64 & \textbf{RePairDrive} & 97.0 & 95.0 & 99.1 & 68,647 & 41.42 \\ \midrule
Top 32 & DrivoR & 98.5 & 97.4 & 99.0 & 17,710 & --- \\
\rowcolor{ourrow}Top 32 & \textbf{RePairDrive} & 98.9 & 98.2 & 99.5 & 13,100 & 26.03 \\ \midrule
Top 16 & DrivoR & 99.1 & 98.8 & 99.4 & 4,754 & --- \\
\rowcolor{ourrow}Top 16 & \textbf{RePairDrive} & 99.4 & 98.9 & 99.6 & 4,024 & 15.36 \\
\bottomrule\end{FittedTable}
\par\medskip
\textbf{(b) Scene-level safety}\par\smallskip
\begin{FittedTable}{8}{l|ccc}\toprule
Method & Viol. scenes \ensuremath{\downarrow} & Mean (base-fail) \ensuremath{\downarrow} & Mean (worst 10\%) \ensuremath{\downarrow} \\ \midrule
DrivoR & 8,153 (67.12\%) & 14.37 & 45.15 \\
\rowcolor{ourrow}\textbf{RePairDrive} & 4,361 (35.90\%) & 8.41 & 35.56 \\
\bottomrule\end{FittedTable}

\par\smallskip
\begin{minipage}{\linewidth}\footnotesize\rmfamily
(a) NC/DAC/DDC are mean scores. Unsafe counts proposals violating any of these constraints. Red. is the reduction from DrivoR.\par
(b) Viol.\ scenes counts scenes with unsafe proposals. Mean (base-fail) is the average number of unsafe proposals per scene over scenes where DrivoR has unsafe proposals. Mean (worst 10\%) is the same average over the 10\% of scenes where DrivoR has the largest number of unsafe proposals.
\end{minipage}
\end{table}
\subsubsection{Results on NAVSIM-v2}

Table~\ref{tab:navsim} compares RePairDrive with recent end-to-end planners on NAVSIM-v2 navtest. RePairDrive achieves state-of-the-art performance with 91.6 EPDMS, improving over DrivoR by 0.9 points. With NC, DAC, and DDC already near saturation, our post-training maintains comparable safety-constraint compliance while improving EP by 1.3 points. Since the Scorer has fewer unsafe proposals to rule out (Table~\ref{tab:proposals}), it can select trajectories that make more progress.

\subsubsection{Results on HUGSIM}

\looseness=-1\relax Table~\ref{tab:hugsim} reports zero-shot closed-loop results on HUGSIM. Under NAVSIM-only training, RePairDrive achieves state-of-the-art performance, improving the average RC from 49.8 to 50.7 and the average \mbox{HD-Score} from 35.7 to 39.9 over DrivoR. The much larger HD-Score gain mainly reflects safer and more comfortable driving, since HD-Score weights RC by safety and comfort. RePairDrive also outperforms Gigapixel-DrivoR and DrivoR + SimScale, which use additional simulator-generated training data~\cite{gigapixel,simscale}. Compared with DrivoR, RePairDrive improves HD-Score on Easy, Medium, and Hard scenarios, with the largest gain on Medium (+15.9 points). DrivoR scores higher on Extreme. In our local rollouts of both planners, six of the 84 Extreme scenarios were completed only by DrivoR. In these scenarios, it drove faster on average (6.4 vs. 3.3 m/s) and passed the adversarial vehicle before the adversary could intercept it. Completing these routes accounts for 4.9 HD-Score points of DrivoR's Extreme advantage.

\begin{figure}[b]\centering
\includegraphics[width=\linewidth]{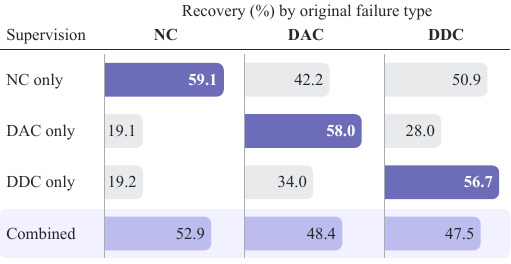}
\caption{\looseness=-1 \textbf{Recovery rates (\%) for single-constraint failures by supervision variant.} Columns are NAVSIM-v2 navtest subsets of DrivoR proposals violating only NC, DAC, or DDC. Recovery requires the same query's post-trained proposal to pass all three. Dark purple marks the highest per column.}\label{fig:recovery}
\end{figure}
\subsubsection{Results on AlpaSim}
Table~\ref{tab:alpasim} reports zero-shot closed-loop results on AlpaSim. RePairDrive improves the scene score from 34.1 to 39.2 (+5.1 points) over DrivoR, with gains across all reported metrics. In particular, failures of the types targeted in training also decrease in closed-loop driving, with at-fault collisions (NC) falling from 15.4\% to 12.0\% and off-road driving (DAC) from 19.7\% to 17.2\% of rollouts.

\subsubsection{Trajectory Proposal Safety Analysis}

Table~\ref{tab:proposals} analyzes proposal-level and scene-level safety using all 64 proposals in each of the 12,146 navtest scenes without human-reference filtering. To compare proposals independently of the Scorers, we also select each model's Top 32 and Top 16 proposals in each scene by ground-truth NAVSIM-v2 score.{\widowpenalty=10000\par}

RePairDrive reduces unsafe proposals by 41.4\% across all 64 proposals per scene. Unsafe proposals also decrease in the Top 32 and Top 16 subsets, and mean NC, DAC, and DDC scores improve in every subset. At the scene level, it reduces the number of scenes with unsafe proposals by 46.5\%. It also reduces unsafe proposals per scene, both in scenes where DrivoR has unsafe proposals and in DrivoR's worst 10\% of scenes.

\begin{figure*}[t]
\centering
\newlength{\qualPanelWidth}
\setlength{\qualPanelWidth}{0.232\linewidth}
\begin{tabular}{@{}c@{\hspace{0.008\linewidth}}c@{\hspace{0.024\linewidth}}c@{\hspace{0.008\linewidth}}c@{}}
\includegraphics[width=\qualPanelWidth]{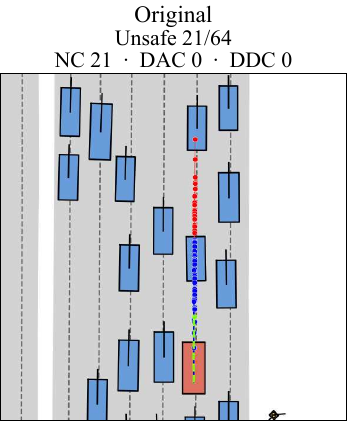} &
\includegraphics[width=\qualPanelWidth]{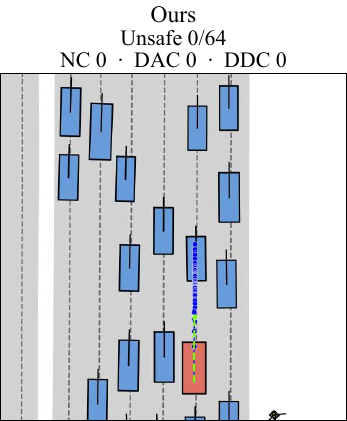} &
\includegraphics[width=\qualPanelWidth]{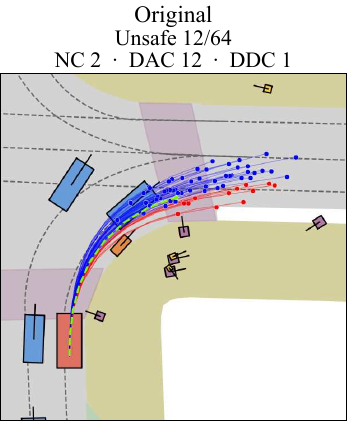} &
\includegraphics[width=\qualPanelWidth]{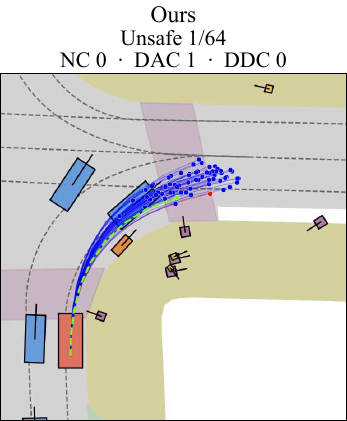} \\[0.014\linewidth]
\includegraphics[width=\qualPanelWidth]{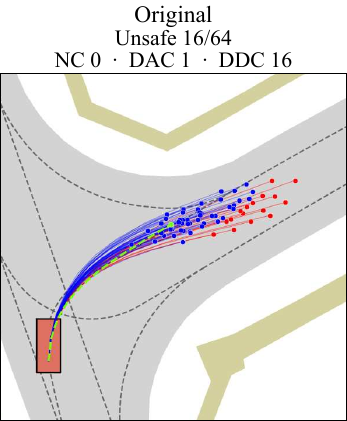} &
\includegraphics[width=\qualPanelWidth]{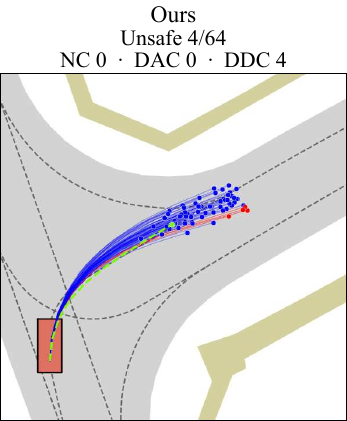} &
\includegraphics[width=\qualPanelWidth]{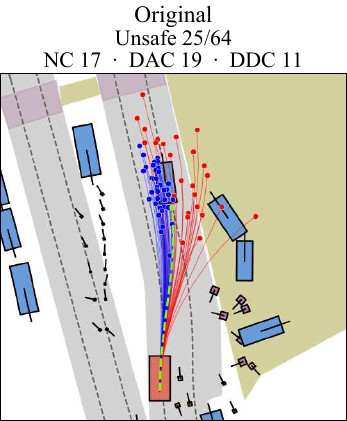} &
\includegraphics[width=\qualPanelWidth]{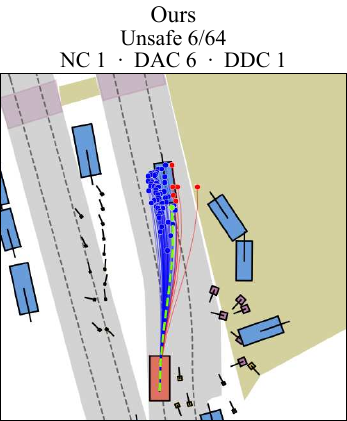}
\end{tabular}\par
\includegraphics[width=0.6382\linewidth]{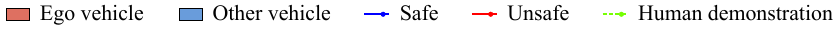}
\caption{\textbf{Proposal distributions in four NAVSIM-v2 navtest scenes.} Each panel shows the 64 proposals of Original (DrivoR) or Ours (RePairDrive). Labels report how many violate at least one constraint (Unsafe), with separate counts for NC, DAC, and DDC.}
\label{fig:qualitative}
\end{figure*}
\subsection{Ablation Studies}
\subsubsection{Constraint-Specific Supervision}

Fig.~\ref{fig:recovery} and Table~\ref{tab:constraints} examine whether supervision for each constraint (NC, DAC, or DDC) corrects its corresponding failures. Each variant uses all NAVSIM trainval targets for the selected constraints. Fig.~\ref{fig:recovery} measures recovery for DrivoR proposals violating only a single constraint. The highest recovery on each single-constraint failure subset is obtained when supervision addresses the same constraint. This shows that supervision can be directed at the failure types that need correction.
\begin{table}[t]\centering\footnotesize
\caption{Ablation of constraint-specific supervision on NAVSIM-v2}\label{tab:constraints}
\begin{FittedTable}{10}{l|cccc}\toprule
Supervision & NC red.\ $\uparrow$ & DAC red.\ $\uparrow$ & DDC red.\ $\uparrow$ & Unsafe red.\ $\uparrow$ \\ \midrule
NC only & \textbf{54.4} & 32.6 & \textbf{55.2} & 41.3 \\
DAC only & 9.2 & \textbf{47.2} & 29.0 & 27.7 \\
DDC only & 13.4 & 14.1 & 48.8 & 16.8 \\
\rowcolor{ourrow}Combined & 49.0 & 38.6 & 47.4 & \textbf{41.4} \\
\bottomrule
\end{FittedTable}

\par\smallskip
\begin{minipage}{\linewidth}\footnotesize\rmfamily
Violation reduction (\%) from DrivoR over all 64 proposals per navtest scene. Unsafe counts proposals violating any of NC, DAC, or DDC.
\end{minipage}
\end{table}

However, same-constraint supervision does not always yield the largest reduction of that violation across all 64 proposals per scene, since this count also includes initially multi-constraint failures and newly introduced violations (Table~\ref{tab:constraints}). NC-only resolves more DDC violations in initially multi-constraint failures and introduces fewer new ones, giving the largest overall DDC reduction. This is because a proposal violates DDC when it drives 2\,m or more against traffic within one second, and the braking learned from NC targets shortens this distance. Combined supervision yields more balanced recovery and reduction across constraints.

\subsubsection{Contrastive Correction Loss}

Table~\ref{tab:loss-components} examines each component of the contrastive correction loss, with the same auxiliary scene tokens in all rows. In Tables~\ref{tab:loss-components} and~\ref{tab:representation}, we adapt each Scorer to its Generator's proposals and retain the original imitation loss during Generator post-training.
\begin{table}[t]\centering\footnotesize
\caption{Ablation of contrastive correction loss on HUGSIM}\label{tab:loss-components}
\begin{FittedTable}{18}{ccc|c|ccccc}\toprule
 &  &  & RC $\uparrow$ & \multicolumn{5}{c}{HD-Score $\uparrow$} \\\cmidrule(lr){4-4}\cmidrule(l){5-9}
Pos. & Neg. & Rep. & Avg. & E & M & H & X & Avg. \\ \midrule
\ensuremath{-} & \ensuremath{-} & \ensuremath{-} & 47.4 & 71.4 & 34.3 & 18.6 & 28.4 & 34.1 \\ \midrule
\ensuremath{\checkmark} & \ensuremath{-} & \ensuremath{-} & 49.0 & 71.5 & 49.0 & 18.7 & 24.3 & 38.6 \\
\ensuremath{\checkmark} & \ensuremath{\checkmark} & \ensuremath{-} & 50.1 & 73.4 & 49.1 & 19.8 & 25.2 & 39.4 \\
\ensuremath{\checkmark} & \ensuremath{\checkmark}\rlap{\ensuremath{{}^{*}}} & \ensuremath{-} & 49.1 & 72.7 & 49.0 & 19.1 & 24.1 & 38.8 \\
\ensuremath{\checkmark} & \ensuremath{-} & \ensuremath{\checkmark} & 49.9 & 73.8 & 49.4 & 18.0 & 25.2 & 39.1 \\
\rowcolor{ourrow}\ensuremath{\checkmark} & \ensuremath{\checkmark} & \ensuremath{\checkmark} & \textbf{50.7} & 73.6 & 50.5 & 19.3 & 25.7 & \textbf{39.9} \\
\bottomrule\end{FittedTable}

\par\smallskip
\begin{minipage}{\linewidth}\footnotesize\rmfamily
E/M/H/X as in Table~\ref{tab:hugsim}. All-off uses DrivoR's original Generator with an adapted Scorer. Pos./Neg./Rep.: positive regression, negative ranking, and unsafe proposal repulsion. $^{*}$Negative ranking uses the mined unsafe proposal $\tau^{0}$ instead of the constructed hard negative $\tau^{-}$.
\end{minipage}
\end{table}
\begin{table}[t]\centering\footnotesize
\caption{Ablation of auxiliary scene tokens on HUGSIM}\label{tab:representation}
\setlength{\tabcolsep}{1pt}
\textbf{(a) Token usage in Generator and Scorer}\par\smallskip
\begin{FittedTable}{16}{cc|c|ccccc}\toprule
 &  & RC $\uparrow$ & \multicolumn{5}{c}{HD-Score $\uparrow$} \\\cmidrule(lr){3-3}\cmidrule(l){4-8}
G & S & Avg. & E & M & H & X & Avg. \\ \midrule
\ensuremath{-} & \ensuremath{-} & 49.4 & 73.9 & 47.6 & 20.5 & 24.7 & 38.9 \\
\ensuremath{-} & \ensuremath{\checkmark} & 50.2 & 73.0 & 48.8 & 20.9 & 25.4 & 39.5 \\
\ensuremath{\checkmark} & \ensuremath{-} & 49.8 & 74.9 & 49.2 & 20.5 & 22.9 & 39.2 \\
\rowcolor{ourrow}\ensuremath{\checkmark} & \ensuremath{\checkmark} & \textbf{50.7} & 73.6 & 50.5 & 19.3 & 25.7 & \textbf{39.9} \\
\bottomrule\end{FittedTable}
\par\medskip
\textbf{(b) Alternatives to auxiliary scene token learning}\par\smallskip
\begin{FittedTable}{14}{l|c|ccccc}\toprule
 & RC $\uparrow$ & \multicolumn{5}{c}{HD-Score $\uparrow$} \\\cmidrule(lr){2-2}\cmidrule(l){3-7}
Strategy & Avg. & E & M & H & X & Avg. \\ \midrule
Perception LoRA & 48.5 & 72.9 & 41.7 & 19.2 & 25.4 & 36.5 \\
Correction-only tokens & 49.2 & 69.2 & 48.4 & 18.2 & 23.4 & 37.7 \\
\rowcolor{ourrow}Ours & \textbf{50.7} & 73.6 & 50.5 & 19.3 & 25.7 & \textbf{39.9} \\
\bottomrule\end{FittedTable}

\par\smallskip
\begin{minipage}{\linewidth}\footnotesize\rmfamily
E/M/H/X as in Table~\ref{tab:hugsim}. (a) G/S: Generator/Scorer.\par
(b) Perception LoRA: vision-encoder LoRA without auxiliary scene tokens.\par
Correction-only tokens: learned with the contrastive correction loss only.
\end{minipage}
\end{table}

Without the contrastive correction loss, the all-off row scores below the published DrivoR result (Table~\ref{tab:hugsim}), so Scorer adaptation and the auxiliary scene tokens alone do not account for the gains in the other rows. Positive regression alone substantially improves HD-Score through direct correction. Adding either negative ranking or unsafe proposal repulsion further improves average RC and HD-Score. Combining all three yields the highest averages, suggesting that negative ranking and unsafe proposal repulsion provide complementary supervision. We also examine the effect of constructing $\tau^{-}$. The variant marked with $^{*}$ uses $\tau^{0}$ in place of $\tau^{-}$ for negative ranking, without unsafe proposal repulsion. Its ranking loss reaches zero at fraction $\rho$ along the line segment from $\tau^{0}$ to $\tau^{+}$, regardless of the safety boundary. Ranking with $\tau^{0}$ yields only a small HD-Score gain over positive regression alone, whereas constructing $\tau^{-}$ strengthens ranking and enables unsafe proposal repulsion, raising average HD-Score by 1.1 points over the $^{*}$ variant.

\subsubsection{Auxiliary Scene Tokens}

Table~\ref{tab:representation}(a) ablates the use of auxiliary scene tokens in the Generator and the Scorer. Even without auxiliary scene tokens, the post-trained planner achieves a higher average HD-Score than every baseline in Table~\ref{tab:hugsim}. Tokens in either module improve average RC and HD-Score, and tokens in both yield the highest averages.

Table~\ref{tab:representation}(b) evaluates whether two simpler alternatives can replace our auxiliary scene token learning (Sec.~\mbox{\ref{sec:aux-learning}}). Perception LoRA replaces the auxiliary scene tokens with LoRA adaptation of the vision encoder during Generator post-training. The correction-only variant learns tokens without the auxiliary network, by backpropagating the contrastive correction loss through the frozen Generator before post-training. Both yield lower average HD-Scores than using no auxiliary scene tokens (Table~\ref{tab:representation}(a)), and only tokens learned through our auxiliary tasks improve on that setting.

\subsection{Qualitative Results}\label{sec:qualitative}
Fig.~\ref{fig:qualitative} shows four navtest scenes where DrivoR's unsafe proposals mainly violate NC, DAC, DDC, or all three. RePairDrive yields fewer unsafe proposals in each scene and still produces multiple safe alternatives, such as trajectories that reach an adjacent lane or follow the lead vehicle over different distances.

\section{Conclusion}\label{sec:conclusion}
We present RePairDrive, a contrastive post-training framework that reduces safety violations across the proposal set of a selection-based planner. It constructs positive targets from the base Generator's own unsafe proposals and pairs them with hard negatives near the safety boundary, supervising both the correction of each failure and that boundary. Post-training reduces DrivoR's unsafe proposals by 41.4\% on NAVSIM-v2 navtest, and the full planner improves EPDMS on NAVSIM-v2, HD-Score on zero-shot HUGSIM, and the scene score on AlpaSim.

\end{document}